%% file: main.tex
\pdfoutput=1
\documentclass[letterpaper,10 pt,conference]{ieeeconf}
\IEEEoverridecommandlockouts
\usepackage[T1]{fontenc}
\usepackage{mathptmx}
\usepackage{amsmath,amssymb,graphicx,booktabs,array}
\graphicspath{{figures/}}
\usepackage{xcolor}
\usepackage{eso-pic}
\usepackage[hidelinks]{hyperref}
\definecolor{ours}{HTML}{137C72}
\definecolor{human}{HTML}{BD672B}
\definecolor{muted}{HTML}{586A80}

\input{figures.tex}
\title{\LARGE\bf EleNav: Sim-to-Real Social Navigation in Dynamic Elevator Scenes\protect\\ with a Code World Model}
\newif\ifanonymous
\anonymousfalse
\ifanonymous
\author{\phantom{Anonymous Authors}}
\else
\author{Yitong Li$^{1,2}$, Zhen Luo$^{2}$, Luyang Mei$^{1}$, Jinchuan Zhang$^{2,3}$, Ziquan Lan$^{2}$, Wanyu Li$^{1,2}$,\\
Xincheng Tang$^{1,2}$, Wenkang Hu$^{1,2}$, Lai Jiang$^{1,2}$, Zhengjie Shu$^{1,2,3}$, and Ruigang Yang$^{1,2,\dagger}$%
\thanks{$^{1}$Shanghai Jiao Tong University, Shanghai, China.}%
\thanks{$^{2}$NeoWa Robotics, Shanghai, China.}%
\thanks{$^{3}$The University of Hong Kong, Hong Kong, China.}%
\thanks{$^{\dagger}$Corresponding author.}%
\thanks{Project page: \url{https://li-yitong.github.io/EleNav/}}}
\fi
\begin{document}
\AddToShipoutPictureBG*{\AtPageUpperLeft{\put(0,-24){\makebox[\paperwidth]{\parbox[t]{0.78\paperwidth}{\centering\footnotesize This work has been submitted to the IEEE for possible publication. Copyright may be transferred without notice, after which this version may no longer be accessible.}}}}}
\maketitle
\thispagestyle{empty}
\pagestyle{empty}

\begin{abstract}
\input{sections/0-abstract}\end{abstract}
\suppressfloats[t]%

\input{sections/1-introduction}
\input{sections/2-related-work}

\input{sections/3-benchmark}

\input{sections/4-method}
\input{sections/5-experiments}

\input{sections/6-real-robot}

\input{sections/7-discussion}

\input{sections/8-conclusion}

\input{sections/9-references}
\end{document}

%% file: figures.tex
\newcommand{\ElevNavSystemFigure}{\begin{figure*}[t]\centering
\includegraphics[width=\textwidth]{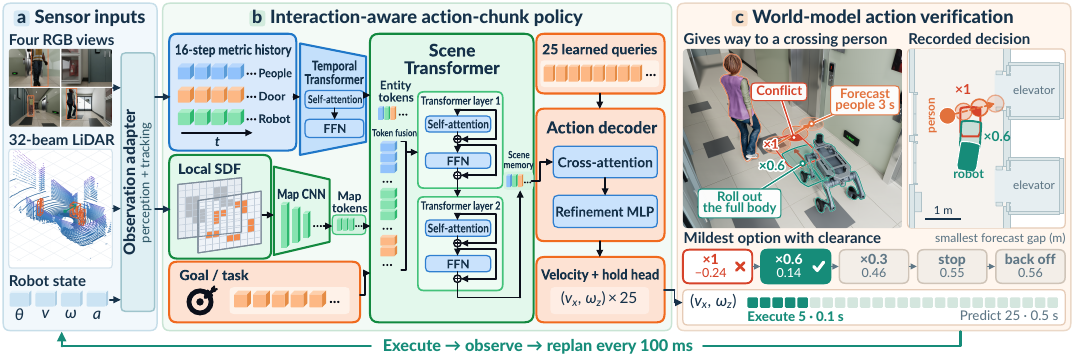}
\caption{EleNav. (a) Camera and LiDAR samples (recorded in the simulated lobby; orange: detected people) become metric person, door, robot, and map observations; the robot's past positions are not inputs. (b) A temporal Transformer encodes 16-step histories, a scene Transformer fuses entity, map, goal, and task tokens, and 25 learned queries decode a velocity chunk and a hold probability. (c) Before execution, the world model extrapolates the tracked people 3\,s ahead and rolls the chunk out with the robot's full footprint; the mildest option that keeps the clearance is executed: the chunk unchanged ($\times1$), the same path at $\times0.6$ or $\times0.3$ speed, a stop, or a straight back-off; five commands are executed before replanning after 100\,ms. Both pictures show one recorded decision of a crossing test episode, recomputed from its log: the frame re-rendered in Isaac Sim (left) and the plan (right); red: rollout of $\times1$, which overlaps the person's forecast (orange) 2\,s ahead; teal: robot and the executed $\times0.6$ rollout at that moment. In the frame, the discs are the person's forecast after 1, 2, and 3\,s, the filled red patch is the overlap that rules $\times1$ out, and the thin lines are the robot's own path in each rollout; the robot slows to give way.}\label{fig:pipeline}\end{figure*}}
\newcommand{\ElevNavDataFigure}{\begin{figure*}[t]\centering
\includegraphics[width=\textwidth]{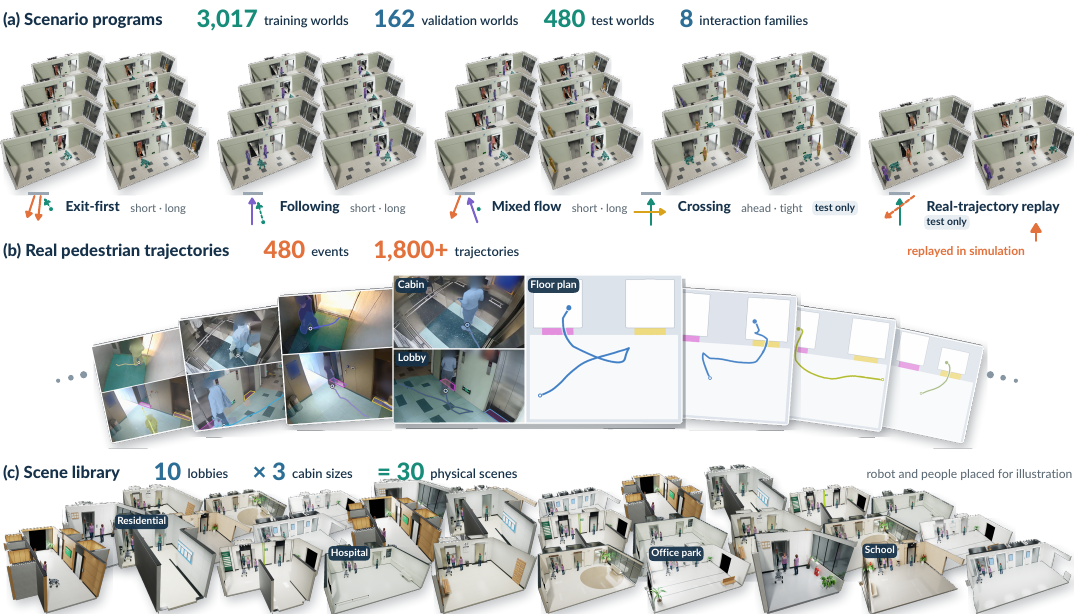}
\caption{The benchmark. (a)~Scenario programs: representative simulated test worlds and real-trajectory replays, grouped by interaction; each is the simulated lobby at one moment of EleNav's episode (robot teal; people leaving orange, boarding violet, crossing amber). (b)~Annotated real pedestrian data (480 elevator events and 1,800+ trajectories): cabin camera, lobby camera, and floor plan (heads and on-screen text blurred), the source of the real-trajectory replays. (c)~The scene library: ten lobbies in three cabin sizes with collision geometry and actuated doors; robot and pedestrians placed for illustration.}\label{fig:data}\end{figure*}}
\newcommand{\ElevNavTeaserFigure}{\begin{figure}[t]\centering
\includegraphics[width=\columnwidth]{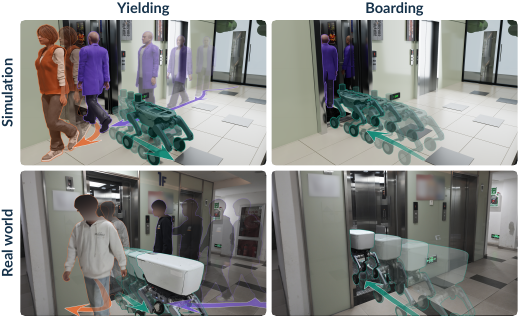}
\caption{EleNav, trained only in simulation, in mixed flow at an elevator: in simulation (top) and in the real world on a Unitree A2-W (bottom). Left: a boarder walks up, and the robot backs off and waits while a passenger exits and the boarder boards. Right: it boards last. Faded copies are earlier moments; ribbons show motion on the floor. Teal: robot; orange: passenger; violet: boarder. Top: a recorded test episode re-rendered in Isaac Sim (cut-away view), not a replay of the real run. Bottom: composites of one real run in one fixed view; heads, notices, and boards are blurred.}\label{fig:teaser}\end{figure}}
\newcommand{\ElevNavExamplesFigure}{\begin{figure*}[t]\centering
\includegraphics[width=\textwidth]{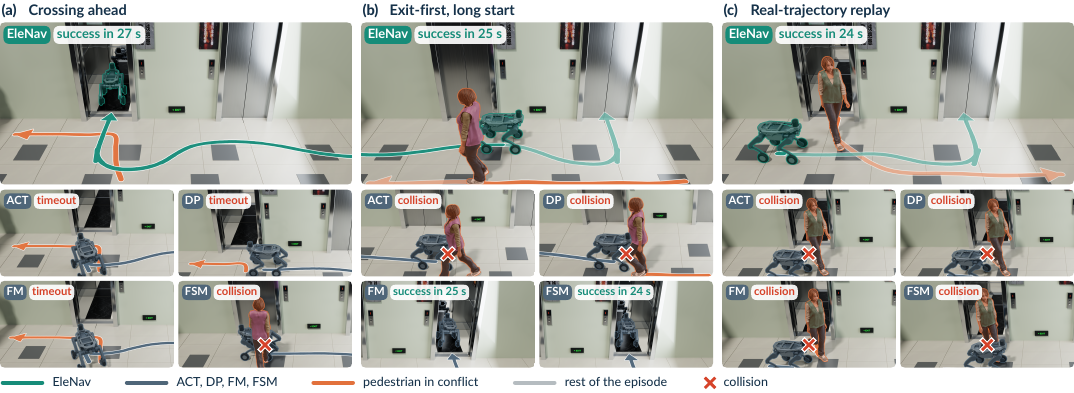}
\caption{The five methods in three interactions (first seeds), each a world EleNav solves: (a)~crossing ahead (ACT, DP, FM time out); (b)~exit-first after a long approach, with an oncoming pedestrian (ACT, DP collide); (c)~a real-trajectory replay (ACT, DP, FM collide). Episodes re-rendered in Isaac Sim (cut-away view, paths drawn in, actors tinted). Large frames: (a)~at rest in the cabin; (b), (c)~closest approach. Small frames: first collision or, if none, when EleNav rests in the cabin.}\label{fig:examples}\end{figure*}}
\newcommand{\ElevNavCurvesFigure}{\begin{figure}[t]\centering
\includegraphics[width=\columnwidth]{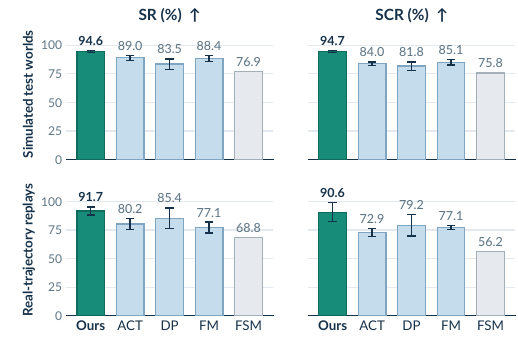}
\caption{Results on the 480 simulated test worlds (top) and on the 480 real-trajectory replays (bottom): SR and SCR. Mean and SD over three training seeds; FSM: one run.}\label{fig:curves}\end{figure}}
\newcommand{\ElevNavRealFigure}{\begin{figure*}[t]\centering
\includegraphics[width=\textwidth]{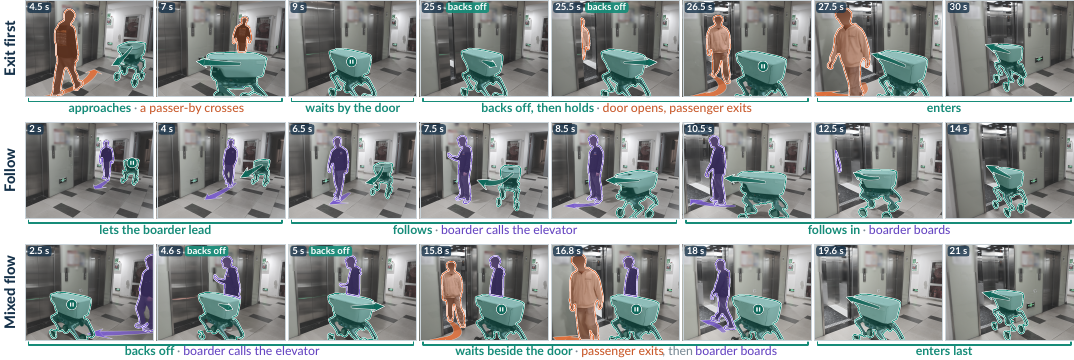}
\caption{EleNav on the A2-W in a real lobby: one run of each interaction (exit first and follow after a long approach, mixed flow from a start at the door). Teal: robot; violet: boarder; orange: passenger or passer-by. Ribbons: paths of people (floor) and robot (from its box; short moves: direction); \textit{backs off}: reversing away from the door; $\parallel$: holding still; brackets: what robot and people do; times from run start. Faces, notices, and boards are blurred.}\label{fig:real}\end{figure*}}

%% file: sections/0-abstract.tex
Embodied agents are moving from the laboratory into the open human world, making courteous navigation among people a defining requirement for human--robot coexistence. Elevators, which robots must share with people to serve multi-floor buildings, pose this requirement at its most demanding: within a narrow doorway and a fleeting time window, a robot must resolve right-of-way conflicts with exiting, entering, and crossing pedestrians. We present EleNav, which learns such courtesy entirely in simulation and transfers it zero-shot to a real robot. A code world model generates the worlds in which an interaction-aware action-chunk policy learns to reason jointly about pedestrians, doors, and scene geometry from camera and LiDAR, and at deployment predicts pedestrian motion to correct unsafe actions before execution. Across 480 simulated test worlds, EleNav achieves a 94.6\,$\pm$\,1.0\% success rate and a 94.7\,$\pm$\,0.8\% social compliance rate, outperforming ACT, Diffusion Policy, and Flow Matching; in 480 real-trajectory replays, its success rate is 91.7\% versus 77.1--85.4\%. On a wheeled-legged Unitree A2-W among people in a real elevator lobby, it succeeds in 56 of 60 trials (93.3\%).

%% file: sections/1-introduction.tex
\section{Introduction}
\ElevNavTeaserFigure
\ElevNavDataFigure
Embodied agents are rapidly moving from the laboratory into the open human world, where they will operate alongside people in homes, workplaces, and public buildings. This transition makes courteous navigation a defining requirement for human--robot coexistence: robots must move among people not merely without collision, but in accordance with the social etiquette that human society demands. The requirement is already pressing: wheeled-legged robots, which unite the efficiency of wheels with the all-terrain mobility of legs, navigate cities autonomously, with implications for last-mile delivery~\cite{lee2024}; we adopt one, the Unitree A2-W. Operating across multi-floor buildings, such robots must share elevators with people. Elevator control, a building-integrated system that lets robots move between floors~\cite{adachi2025}, solves only the mechanical side of this problem, at considerable expense~\cite{schulze2025}. The social side remains hand-scripted and inverts the order of courtesy: robots wait for an empty cabin and ask to ride alone~\cite{schulze2025}, or enter in a fixed order while the building asks passengers to make room~\cite{adachi2025}. In both cases, it is people who make way for the robot. Yet sharing an elevator is a social act governed by etiquette, and a robot that shares it is held to the same norms as every passenger~\cite{nkim2026}. We therefore argue that the elevator is the most demanding testbed of courteous social navigation, which observes social etiquette beyond avoiding collisions.

We formalize this capability as \emph{elevator social navigation}: using onboard perception and a given static map, a robot must share the elevator with people, navigating the lobby, doorway, and cabin among exiting, entering, and crossing pedestrians safely and in accordance with social etiquette. The task pushes the core challenges of social navigation to their extreme (Fig.~\ref{fig:teaser}). \emph{Right-of-way conflicts under extreme confinement:} a doorway admitting one party at a time leaves no detour, invalidating the spatial avoidance on which open-space navigation relies. \emph{Implicit social norms:} etiquette (exiting passengers first, yielding to pedestrians, keeping people comfortable) is unwritten and context-dependent; it cannot be reduced to collision avoidance, and a collision-free trajectory can be socially unacceptable. \emph{Highly dynamic interaction under partial observability:} passengers stay hidden until doors open, late riders and bystanders appear abruptly, and doors close within seconds, so reactive decisions come too late. These challenges also defeat learning from real data: real-robot demonstrations require live passenger traffic and are prohibitively expensive and hard to repeat, and imitation alone does not extend to encounters absent from the demonstrations.

To address these challenges, we present EleNav, a unified sim-to-real framework that trains a neural policy entirely in simulation and deploys it zero-shot on a real robot. It rests on one insight: how pedestrians move, how doors operate, and how a courteous robot responds can be written as executable code. Such a code world model~\cite{tang2024,dainese2024} runs forward from any state~\cite{li2025wm,hu2026}, so it can generate the worlds from which the policy learns, replacing real-robot data, and roll every action forward before execution. EleNav realizes this insight in three key designs. \emph{(i) A world-model data engine} turns social etiquette into scalable training data: following program-generated simulation~\cite{hua2024,gong2025}, it writes each interaction as an executable scenario program and runs it in Isaac Sim with camera and LiDAR sensing, yielding thousands of diverse demonstrations. \emph{(ii) An interaction-aware action-chunk policy}, the neural core of EleNav, learns from these demonstrations how to act. Extending action-chunk imitation~\cite{zhao2023,chi2023,lipman2023}, it takes the tracked positions and velocities of pedestrians, the door state, and the scene geometry, reasons jointly over their interactions, and outputs velocity commands to yield, wait, back off, or proceed. \emph{(iii) World-model action verification} gives the learned policy foresight: before the robot executes an action, the world model rolls the same pedestrian tracks and the action forward and corrects it as little as needed to preserve clearance, carrying courtesy into encounters that no demonstration contains.

Our contributions are:
\begin{itemize}
\item \textbf{Problem and framework.} We formulate elevator social navigation and propose EleNav, a sim-to-real framework whose code world model generates the training worlds of an interaction-aware neural policy and verifies its actions.
\item \textbf{Benchmark.} We build a benchmark suite from scenario programs (Fig.~\ref{fig:data}): more than 10,000 simulated worlds in eleven lobbies, from schools and office parks to residential buildings and hospitals, among them the 3,017 training and 480 test worlds of our experiments; 480 real-trajectory replays; and a social compliance rate (SCR) that scores safety, yielding, and comfort.
\item \textbf{Real-robot system.} We deploy EleNav zero-shot on a Unitree A2-W, which completes exit-first, following, and mixed-flow interactions among people in a real elevator lobby with a high success rate.
\end{itemize}
Trained only in simulation, EleNav succeeds in 94.6\% of 480 simulated test worlds and 91.7\% of 480 real-trajectory replays, against 83.5--89.0\% and 77.1--85.4\% for ACT, Diffusion Policy, and Flow Matching, and in 56 of 60 real-world trials (93.3\%).

%% file: sections/2-related-work.tex
\section{Related Work}
\ElevNavSystemFigure
\subsection{Elevators and social navigation}
Human-aware navigation addresses social expectations beyond collision avoidance~\cite{kruse2013}. In elevators, Gallo et al.\ show that imitating people does not by itself yield acceptable robot proxemics or priority~\cite{gallo2022}, and Racca et al.\ select waiting locations from expert-annotated scenes~\cite{racca2025}; neither addresses when to pass through the moving doors. Closest to our task, PioneeR~\cite{kim2025} learns elevator co-boarding for a wheeled robot with 2D LiDAR from teleoperated demonstrations, a privileged lookahead teacher, and a student that imitates its single-step velocity commands among social-force pedestrians. EleNav learns from demonstrations generated entirely in simulation, predicts multi-step velocity chunks that a world model verifies before execution, and runs on histories estimated from cameras and LiDAR.

Crowd navigation models interactions with attention and Transformers~\cite{chen2019,wang2023,liuheight2026}; model-based methods optimize robot motion jointly with predicted human responses~\cite{samavi2025,samavidiff2025}, mixed-strategy games~\cite{sun2025}, or learned priors with sampling optimization~\cite{kumar2025}. These methods target open crowds; a doorway adds moving doors, exit priority, and a stop with the whole body inside the cabin. Pedestrian and robot datasets~\cite{pellegrini2009,lerner2007,rudenko2020,martin2023,karnan2022} record crowds and teleoperated driving, and SocNavBench~\cite{biswas2021} replays them in simulation; none covers elevator doorways.

\subsection{World models and action generation}
World models let an embodied agent predict how a scene evolves and plan or verify its actions against the prediction~\cite{li2025wm}; policies have even been trained entirely inside one~\cite{ha2018}; in social navigation, learned action-conditioned world models have been coupled with planning~\cite{hu2026}. Code world models express the model as an executable program~\cite{tang2024,dainese2024}, and language models are now trained to predict program execution itself~\cite{cwm2025}. EleNav's world model is of this kind: it generates the worlds its policy learns from and, at deployment, verifies each chunk, changing it as little as possible, as safety filters do~\cite{ames2019,alshiekh2018,hsu2024}. The chunks themselves follow action-chunk imitation: ACT predicts chunks with a conditional VAE and temporal ensembling~\cite{zhao2023}, Diffusion Policy generates actions by denoising~\cite{chi2023}, and Flow Matching learns vector fields along probability paths~\cite{lipman2023}. Our baselines adapt them to the same observation encoder and training data.

\subsection{Simulation from programs}
Program-generated simulation has begun to replace real data collection in robot learning: language and vision-language models generate the tasks and scenes, and policies trained on the resulting demonstrations transfer to real robots zero-shot~\cite{hua2024,gong2025}. These pipelines address manipulation; for navigation among people, GROVE generates pedestrian behavior from language~\cite{nguyen2026}, and ReaDy-Go trains visual navigation in Gaussian-splat scenes with moving people~\cite{yoo2026}, both without moving doors or elevator etiquette. EleNav programs the whole interaction of people, doors, and a courteous robot and renders it through simulated cameras and LiDAR instead of distilling privileged pedestrian states~\cite{monaci2022}.

%% file: sections/3-benchmark.tex
\section{Problem and Benchmark}
\label{sec:task}
\begin{table*}[t]
\caption{Closed-loop results with simulated camera and RTX LiDAR perception on the 480 simulated test worlds and on the 480 real-trajectory replays: means over three training seeds (FSM: one run), each model run once per world, with the sample SD over the seeds for SR and SCR. Collision: share of episodes, in percent, in which the robot collides with a pedestrian; Yielding and Comfort: share without the respective violation; SCR is the share without any of the three violations (Section~\ref{sec:task}).}
\label{tab:main}\centering\footnotesize
\setlength{\tabcolsep}{3pt}
\begin{tabular*}{\textwidth}{@{\extracolsep{\fill}}lcccccccccc@{}}
\toprule
& \multicolumn{5}{c}{Simulated test worlds (480)} & \multicolumn{5}{c}{Real-trajectory replays (480)}\\
\cmidrule(lr){2-6}\cmidrule(lr){7-11}
Method & SR\,\%$\uparrow$ & Collision$\downarrow$ & Yielding$\uparrow$ & Comfort$\uparrow$ & SCR\,\%$\uparrow$ & SR\,\%$\uparrow$ & Collision$\downarrow$ & Yielding$\uparrow$ & Comfort$\uparrow$ & SCR\,\%$\uparrow$\\
\midrule
EleNav (ours) & \textbf{94.6}$\pm$1.0 & 2.8 & 100.0 & 97.2 & \textbf{94.7}$\pm$0.8 & \textbf{91.7}$\pm$3.6 & 7.3 & 100.0 & 97.9 & \textbf{90.6}$\pm$8.3\\
ACT~\cite{zhao2023} & 89.0$\pm$2.2 & 9.8 & 97.8 & 91.3 & 84.0$\pm$1.5 & 80.2$\pm$4.8 & 16.7 & 100.0 & 89.6 & 72.9$\pm$3.6\\
DP~\cite{chi2023} & 83.5$\pm$4.7 & 11.6 & 97.4 & 90.8 & 81.8$\pm$3.8 & 85.4$\pm$9.0 & 12.5 & 100.0 & 91.7 & 79.2$\pm$9.5\\
FM~\cite{lipman2023} & 88.4$\pm$2.6 & 9.1 & 98.5 & 92.3 & 85.1$\pm$2.5 & 77.1$\pm$4.8 & 16.7 & 100.0 & 93.8 & 77.1$\pm$1.8\\
FSM & 76.9 & 23.1 & 98.1 & 98.5 & 75.8 & 68.8 & 28.1 & 100.0 & 81.2 & 56.2\\
\bottomrule
\end{tabular*}
\end{table*}
\subsection{Task and metrics}
The map provides traversable floor, doorway and door geometry, and a goal region in the cabin. Doors start closing 5\,s after the last person has crossed the doorway. Navigation success (SR) requires full-body passage through the doorway, arrival of the reference point in the goal region, and a stable stop before the deadline, without any collision. The social compliance rate (SCR) is the share of the $N$ episodes that show none of three kinds of violation:
\begin{equation}
\mathrm{SCR}=\frac{1}{N}\sum_{e=1}^{N}\bigl(1-v_{\mathrm{s}}(e)\bigr)\bigl(1-v_{\mathrm{y}}(e)\bigr)\bigl(1-v_{\mathrm{c}}(e)\bigr).
\label{eq:scr}
\end{equation}
Collision: $v_{\mathrm{s}}(e)=1$ if the robot collides with a pedestrian. Yielding: $v_{\mathrm{y}}(e)=1$ if the robot fails to yield or breaks a doorway rule. A person has right of way where the constant-velocity paths of robot and person meet at a point that both reach within $T_y=2$\,s, if the person reaches it more than 0.3\,s earlier or is walking outward from the door. At a priority conflict, the robot fails to yield if it passes the conflict point first with the person following within $T_y$, or if it collides with the person who has right of way. The doorway rules forbid entering while a person in the doorway walks out, staying more than 0.5\,s in the doorway on the path of an approaching person within 1\,m or just behind the cabin door while others pass it, and passing a person who queued earlier. Comfort: $v_{\mathrm{c}}(e)=1$ if $\Delta t\sum_{t}\mathbf{1}[c_t<d_s]>t_c$, summed over the steps of length $\Delta t$ with any part of the body outside the cabin, where $c_t$ is the clearance between the body surface and the nearest person, $d_s=0.20$\,m~\cite{chen2019}, and $t_c=0.5$\,s. We report SR and SCR and, with SCR, the share of episodes that comply with each of its three parts.

\subsection{Scenario programs}
The simulated evaluation lobby (Fig.~\ref{fig:data}a) has two elevator doors 2.8\,m apart, about 0.93\,m clear width, and $1.5\times1.5$\,m cabins; the robot is a full-size Unitree A2-W model in Isaac Sim with simulated cameras and LiDAR. The scene library of the benchmark adds ten lobbies modeled on schools, office parks, residential buildings, and hospitals, with one to four elevators (Fig.~\ref{fig:data}c); each comes in three cabin and door sizes with collision geometry, actuated doors, and a semantic map. Six scripts cover the three interactions, each from two kinds of start. Short scripts start at the door, with the robot's front 0.60--0.75\,m from the door wall. In exit-first scripts, passengers leave the cabin when the doors open; the robot backs off just far enough for them to pass and enters as soon as they no longer block its way, without waiting for them to leave the lobby. In following scripts, a person comes to board the same elevator; the robot gives way, lets the person board, and follows at a safe gap. In mixed flow, passengers exit, waiting people board, and the robot enters last. Long scripts start 2.1--5.1\,m from the door, about half of them already moving; in exit-first and mixed flow, a person walks toward the robot, which sidesteps without stopping.

Each world is an executable scenario program: it fixes before execution every person's route, speed, and timing, the door schedule, and the robot reference. People have their own start, goal, and route with random waypoints and speeds rather than route templates, and robot starts, door side, and timing are randomized. Worlds whose reference fails clearance, smoothness, door-timing, or alignment checks are discarded without regard to any outcome.

All worlds of the benchmark are simulated: across its eleven lobbies, the scenario programs generate more than 10,000 worlds, and the experiments use 3,017 training worlds (one demonstration each; 783,310 training samples), 162 validation worlds, and 480 test worlds of the evaluation lobby. The training worlds comprise the six scripts and door-side variants from the same generator, with ranges set by hand: the robot already waits beside the door, people stand in the cabin throughout, boarders walk in as the door opens, passengers leave late, the door is open from the start, or nobody uses the door.

\ElevNavExamplesFigure
\subsection{Test set}
The 480 test worlds were fixed before any model was evaluated on them and form eight families of 60. Six families are the six scripts with new random seeds. The two crossing families are long-approach following worlds in which a person additionally walks across the robot's planned route 1--1.8\,s (crossing ahead) or 0.45--0.95\,s (crossing tight) before the planned robot reaches the crossing point and then walks on ahead of it. The planned reference keeps 0.2--0.25\,m from that person, so every test world has a feasible scripted solution. No training world contains such a crossing.

\subsection{Real-trajectory replays}
We annotated 480 elevator events recorded by fixed surveillance cameras at three sites, comprising 1,800+ pedestrian trajectories (Fig.~\ref{fig:data}b). Foot keypoints detected in every frame are projected to a metric floor frame per camera and filtered causally at 10\,Hz; lobby and cabin views are associated geometrically, without appearance re-identification, and every event was reviewed in a synchronized camera and top-view replay. The trajectories are not used for training. For closed-loop testing, the trajectories of eight of the recorded pedestrians are replayed in the simulated lobby, placed and timed by fixed rules: the pedestrian leaves the neighboring elevator and crosses the robot's route with the recorded speed profile, passing the crossing point 2.3--3.5\,s before a robot that drives on as planned. This gives 480 real-trajectory replays. Replayed pedestrians keep to their recorded paths and never give way to the robot, so every conflict must be resolved by the robot alone. Only floor trajectories are used; they carry no images or identities.

%% file: sections/4-method.tex
\section{Method}
\label{sec:method}
EleNav places a neural policy in a code world model (Fig.~\ref{fig:pipeline}). The world model $\mathcal{W}$ is written as executable code over the state of the elevator scene (robot, pedestrians, doors, and map) and offers two operations. \emph{Generation}, $\mathcal{W}_g(\xi)$, turns scenario parameters $\xi$ into a complete interactive world and, executed in Isaac Sim with simulated sensors, into a demonstration. \emph{Prediction}, $\mathcal{W}_p(o_t,A)$, rolls the scene observed in $o_t$ forward under a candidate action chunk $A$. The policy $\pi_\theta$, the only learned component, learns from the first, and each of its actions is verified with the second:
\begin{equation}
\begin{aligned}
&\mathcal{D}=\{\mathcal{W}_g(\xi_i)\}_{i=1}^{N},\qquad \theta=\arg\min_{\vartheta}\mathcal{L}(\vartheta;\mathcal{D}),\\
&A_t^{\star}=\arg\min_{A\in\mathcal{C}(A_t)}\rho(A)\ \ \text{s.t.}\ \ \mathcal{W}_p(o_t,A)\in\mathcal{S}_c,
\end{aligned}
\label{eq:framework}
\end{equation}
where $A_t=\pi_\theta(o_t)$ is the policy's proposal, $\mathcal{C}(A_t)$ contains the proposal and its alternatives, $\rho$ is the cost of deviating from it, and $\mathcal{S}_c$ is the set of courteous futures; the robot executes $A_t^{\star}$. The constrained selection applies when a feasible candidate exists; otherwise, $A_t^{\star}$ is the candidate in $\mathcal{C}(A_t)$ with the largest predicted clearance.

\subsection{World-model data engine}
For training, the world model acts as a data engine. EleNav executes every kept scenario program of Section~\ref{sec:task} in Isaac Sim, as a complete world in which people walk, doors move, and a courteous robot responds. A feedback controller tracks the planned reference while four RGB cameras and a 32-beam RTX LiDAR, placed as on the A2-W, are rendered, and an observation adapter estimates the policy's inputs from this sensor data: it segments and tracks people to estimate their positions and velocities, reads the door state from LiDAR returns inside the mapped door aperture, and keeps unobserved space occupied in the obstacle map. The reference is planned with every person's future route and the door schedule known: along candidate paths through the script's waiting, backed-off, and entry poses, dynamic programming finds the cheapest speed profile that keeps clear of every person, meets the door schedule, and respects speed, acceleration, and turn-rate limits. The policy receives none of this and learns to act from the sensor data alone. Observations and executed commands form a demonstration only if the episode passes an automatic audit (every executed episode passed); all demonstrations keep at least 0.21\,m from people outside the doorway.

\subsection{Interaction-aware action-chunk policy}
The policy receives 16-step histories of the robot, people, and doors in the current robot frame, with validity masks that distinguish missing observations from observed absence, and two $32\times32$ signed-distance channels at 0.2\,m resolution for fixed and current obstacle geometry; the goal polygon and doorway orientation give task context. We omit the robot's past positions and commands to keep action prediction responsive when execution-time verification adjusts the motion.

From the histories $O_t$, the map $M_t$, and the goal and task $G$, which form the observation $o_t$, the policy predicts $H=25$ controls at $\Delta t=0.02$\,s,
\begin{equation}
 A_t = \pi_\theta(O_t,M_t,G),\qquad
 A_t[k]=(v_{x,t+k},\omega_{z,t+k}),
\end{equation}
a 0.5\,s chunk of which the first $K=5$ controls are executed before replanning, giving a 100\,ms decision period. Robot, human, and door histories are embedded with type and time encodings and processed by a temporal Transformer. A scene Transformer combines the resulting entity tokens with goal, task, and convolutional map tokens, and learned action queries attend to the scene memory. A bounded head outputs the velocity chunk; auxiliary heads predict future pose and a hold probability. The model has width 256 and 3.09\,M parameters. Command limits (1.1\,m/s, 0.65\,rad/s) and a quiet-command hold rule are part of the execution settings shared by all methods.

\subsection{World-model action verification}
The policy proposes an action chunk from the observed scene; the world model then tests what executing it would lead to (Fig.~\ref{fig:pipeline}c). \emph{Imagined futures:} from the current observation, $\mathcal{W}_p$ rolls the scene forward over $T=3$\,s. Every walking pedestrian $j$ continues its tracked motion, nominally $\hat{p}_j(\tau)=p_j+v_j\tau$, and the robot follows a candidate chunk $A$ through its kinematics, sweeping its full footprint $\mathcal{B}(\tau;A)$. \emph{Courtesy as a constraint:} a future is courteous, $\mathcal{W}_p(o_t,A)\in\mathcal{S}_c$, if the footprint keeps a margin from every walking pedestrian throughout,
\begin{equation}
\mathrm{dist}\bigl(\mathcal{B}(\tau;A),\hat{p}_j(\tau)\bigr)-r_j\ge\delta(\tau),\quad 0\le\tau\le T,
\end{equation}
where $r_j$ is the pedestrian's radius and $\delta(\tau)=0.30-0.10\max(0,\tau-0.5)$\,m is strict for the imminent future and relaxes where the forecast grows uncertain; a second test keeps the body clear of a door not yet seen open. \emph{Minimal intervention:} the candidates $\mathcal{C}(A_t)$ are a graded set of candidate responses: the proposal itself, the same path at reduced speed, a stop, and a straight back-off, with the cost $\rho$ growing in this order. The robot thus executes the mildest response whose future is courteous, and a proposal that is already courteous is executed unchanged. The route and the interactions learned from demonstrations, waiting, backing off, and entering at the door, and passing oncoming people, remain the policy's. Its parameters and the input change above were fixed on development worlds before the test.

\subsection{Training}
The policy is trained on $\mathcal{D}$ by masked behavior cloning with pose and hold supervision and a clean-prefix term:
\begin{equation}
\mathcal{L}=\mathcal{L}_{\mathrm{act}}
 +0.2\mathcal{L}_{\mathrm{pose}}+0.05\mathcal{L}_{\mathrm{hold}}
 +\lambda_c\mathcal{L}_{\mathrm{clean}}.
\end{equation}
The terms average over valid chunk steps with weights $e^{-k\Delta t/0.3}$, $k=0,\dots,24$, which favor the commands executed first. During training, the measured velocities and accelerations in the history are perturbed with small Gaussian noise, and $\mathcal{L}_{\mathrm{clean}}$ applies a SmoothL1 action loss to the five executed controls on unperturbed inputs with dropout disabled ($\lambda_c=1$). EleNav and every learned baseline and ablation are trained from random initialization on the simulated-sensor demonstrations only, with a shared optimization schedule: 80 epochs over the 783,310 samples, batch 256, AdamW with learning rate $3\times10^{-4}$ and cosine decay, uniform sampling, and the last epoch evaluated without checkpoint selection. EleNav and the three baselines are trained with three seeds, the ablations with the first.

%% file: sections/5-experiments.tex
\section{Experiments}
\label{sec:experiments}
Trained only on simulated worlds, EleNav is evaluated at three levels of realism: simulated test worlds, real-trajectory replays, and real-world experiments (Section~\ref{sec:real}).
\subsection{Protocol}
\ElevNavCurvesFigure
\ElevNavRealFigure
\paragraph{Closed loop}
All methods are evaluated in the same Isaac closed loop: cameras and RTX LiDAR are rendered at every step, the adapter of Section~\ref{sec:method} builds the metric inputs, and the commanded chunk drives the same velocity interface. A separate audit program computes the outcomes from the raw records. Each model runs each test world once; an episode in which the simulator fails to start before the model has made a decision is rerun.

\paragraph{Baselines}
ACT, Diffusion Policy (DP), and Flow Matching (FM) use the same observation encoder, training data and optimization schedule, chunk horizon, five-step execution, and command limits. Their state histories retain the robot's past positions, and each uses its generative objective with hold supervision averaged over the chunk. ACT uses a CVAE with zero latent at inference and temporal aggregation; DP uses 100 training and eight DDIM inference steps; FM uses a straight path and four Euler steps. The finite-state machine (FSM) combines five phases for approach, alignment, yielding, entry, and stopping, with constant-velocity pedestrian prediction and 64 parameters. All methods receive the same perception outputs and static map, without access to scripts, person roles, or door schedules. The FSM parameters were tuned on 144 training-world episodes and frozen before testing. Rather than PioneeR~\cite{kim2025}, which relies on 2D LiDAR and teleoperated data of another robot, we compare against action-chunk policies trained on the same demonstrations and inputs.

\paragraph{Statistics}
All methods run on the same worlds, so comparisons are paired by world. We report the mean per-world difference in SR with a 95\% percentile interval from 10,000 bootstrap resamples of worlds within each family, and exact two-sided McNemar tests on discordant worlds. Seed $k$ of each baseline is compared with seed $k$ of EleNav, and all three pairs are evaluated; over seeds, we compare each world's share of successful seeds with the same bootstrap. Every difference called significant in the following has $p<0.01$ after Holm correction within its group of comparisons, such as the nine seed pairs or the ablations.

\subsection{Main results}
On the 480 simulated test worlds, EleNav succeeds in 449--458 episodes over its three seeds ($94.6\pm1.0\%$) and the nine baseline models in 376--439, so every EleNav seed is above every baseline seed (Table~\ref{tab:main}). Paired seed by seed, EleNav leads ACT, DP, and FM in all nine comparisons, by 2.1--15.2 points, significantly in seven ($p<3\times10^{-5}$); over seeds, it leads ACT, the strongest baseline, by 5.6 points (95\% CI 3.6--7.5), FM and DP by 6.2 and 11.0 points, and the FSM by 17.7 (16.0--19.3). Its SCR is $94.7\pm0.8\%$, compared with 81.8--85.1\% for the baselines and 75.8\% for the FSM, and higher in all nine seed pairs, by 7.5--16.5 points ($p\le1.2\times10^{-6}$): it collides in 2.8\% of its episodes against 9.1--11.6\% for the baselines, commits no yielding violation, and keeps the comfort distance in 97.2\% against 90.8--92.3\%. The advantage is particularly clear in the unseen crossing families: EleNav succeeds in 82.8\% of episodes on average over the three seeds, compared with 7.5\% for the FSM. Fig.~\ref{fig:examples} illustrates this behavior in three worlds, and Fig.~\ref{fig:curves} summarizes SR and SCR.

On the 480 real-trajectory replays, EleNav reaches an SR of $91.7\pm3.6\%$ and an SCR of $90.6\pm8.3\%$, against 77.1--85.4\% and 72.9--79.2\% for ACT, DP, and FM and 68.8\% and 56.2\% for the FSM; it collides in 7.3\% of the episodes, against 12.5--16.7\% and 28.1\%.

\begin{table}[b]
\caption{Ablations on the 480 simulated test worlds with the first training seed: EleNav and three variants that each lack one design; the two retrained policies run with verification unchanged. $\Delta$SR: difference to EleNav in points, paired by world, with 95\% CI and McNemar $p$.}
\label{tab:ablation}\centering\footnotesize
\begin{tabular*}{\columnwidth}{@{\extracolsep{\fill}}lccc@{}}
\toprule
Variant & SR\,\% & SCR\,\% & $\Delta$SR [95\% CI], $p$\\
\midrule
EleNav, seed 1 & 93.5 & 94.0 & --\\
\midrule
w/o verification & 89.8 & 86.9 & $-3.8$ [$-5.8$, $-1.7$], $9{\times}10^{-4}$\\
w/o scene attn. & 88.5 & 87.3 & $-5.0$ [$-8.1$, $-1.9$], 0.003\\
w/o map branch & 87.5 & 80.8 & $-6.0$ [$-9.4$, $-2.9$], $4{\times}10^{-4}$\\
\bottomrule
\end{tabular*}
\end{table}
\subsection{Ablations}
Table~\ref{tab:ablation} removes one design at a time from EleNav (first seed). One variant runs the same weights without verification; the other two retrain the policy with the same data, recipe, and seed and run it with verification unchanged: scene self-attention replaced by token-wise residual MLPs (decoder cross-attention kept), or no map branch. The complete framework improves SR over the corresponding variants by 3.8 points through verification, 5.0 through scene attention, and 6.0 through the map branch; the corresponding SCR gains are 7.1, 6.7, and 13.1 points, each significant.

%% file: sections/6-real-robot.tex
\section{Real-World Experiments}
\label{sec:real}
Without any real-world training data, EleNav succeeds in 56 of 60 trials (93.3\%) on a Unitree A2-W among people in a real elevator lobby, covering exit-first, following, and mixed-flow interactions from both door-side and long-approach starts. The robot carries a 32-beam LiDAR and four cameras; an NVIDIA Jetson Orin NX detects people and the door, and the onboard CPU runs tracking, the policy, and world-model verification at 10\,Hz, with a median of 21\,ms per decision. Fig.~\ref{fig:real} shows one run of each interaction in a real elevator lobby: EleNav backs off as the door opens, holds while the passenger exits, and enters; lets a boarder lead and follows them in; and in mixed flow (the run in the bottom row of Fig.~\ref{fig:teaser}) backs off when a boarder comes to call the elevator, waits while a passenger exits and the boarder boards, and enters last.

%% file: sections/7-discussion.tex
\section{Discussion}
\label{sec:discussion}
The code world model makes EleNav's approach repeatable: demonstrations are generated and audited by executable programs, and new interactions can be added without collecting robot demonstrations. Its verifier uses only the policy's own inputs and costs 0.4\,ms per decision on the robot's CPU, allowing the complete framework to transfer to the A2-W.

%% file: sections/8-conclusion.tex
\section{Conclusion}
EleNav builds courteous elevator social navigation on a code world model: it generates the worlds from which a neural policy learns and, at deployment, verifies each action chunk before execution. On 480 simulated test worlds and 480 real-trajectory replays, its success rates of $94.6\%$ and $91.7\%$ exceed those of ACT, Diffusion Policy, and Flow Matching trained on the same data. The same simulation-trained framework transfers zero-shot to a real Unitree A2-W, succeeding in 56 of 60 trials (93.3\%). Future work will scale the code world model to more buildings, learn its predictive side from data, and extend courteous navigation beyond elevators to other spaces that robots share with people.